\documentclass[journal=jcisd8,manuscript=article]{achemso}
\setkeys{acs}{articletitle=true,maxauthors=10,etalmode=truncate}
\SectionNumbersOn
\AtBeginDocument{}

\usepackage[T1]{fontenc}
\usepackage{newtxtext,newtxmath}
\usepackage{graphicx}
\graphicspath{{./}}
\usepackage{booktabs}
\usepackage{makecell}
\usepackage{multirow}
\usepackage{threeparttable}
\usepackage{amsmath}
\usepackage{xcolor}
\usepackage[hidelinks]{hyperref}

\newcommand{\ci}[1]{{\scriptsize[#1]}}
\newcommand{\Voc}{\ensuremath{V_\mathrm{OC}}}
\newcommand{\Jsc}{\ensuremath{J_\mathrm{SC}}}
\newcommand{\pp}{\,pp}

\title{Physics Checks Expose, but Forced Repair Fabricates: Auditing LLM Extraction of Perovskite Solar Cell Data with a Deterministic Provenance Gate}

\author{Hong Cuong Nguyen}
\affiliation[Independent Researcher]{Independent Researcher, Hanoi, Vietnam}
\email{hongcuong0626@gmail.com}
\author{Dinh Long Do}
\affiliation[FPT University]{FPT University, Hanoi, Vietnam}

\abbreviations{LLM, PCE, IPW, IAA, AC1, PABAK, JATS, SQ}

\begin{document}

\begin{tocentry}
\centering
\includegraphics[width=8.25cm,height=4.45cm]{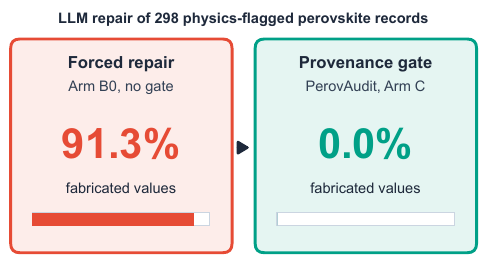}
\end{tocentry}

\begin{abstract}
Large language models (LLMs) are increasingly used to build materials databases from the literature, often testing extracted records against physical rules and asking the model to repair failures. We tested this safeguard on 15,139 device records from 1,785 open-access perovskite solar cell articles. Deterministic rules flagged 462 records (3.05\%). An inverse-probability-weighted audit of a stratified 100-paper gold set showed that 71.56\% (95\% CI 56.31--85.46\%) of flagged records faithfully reproduce source-article inconsistencies, whereas 44.74\% (33.41--56.30\%) of unflagged records carry silent errors, mostly scope over-extractions invisible to single-record rules. Under forced repair, arm-blind dual adjudication classified 91.28\% of GPT outputs (272/298) and 85.33\% of Qwen outputs (128/150) as constraint-satisfying fabrication: values changed to pass the current--voltage identity while contradicting the source, even for mismatches of at most 2\%. Adding only an abstention option left 17.11--40.27\% fabrication; a provenance-grounded prompt that also forbids back-calculation lowered it to 0.00\% and 0.67\% (Holm-adjusted McNemar $p = 7.91\times10^{-82}$ and $2.35\times10^{-38}$). A zero-token provenance gate removed the remaining case but recovered fewer injected errors (56\% versus 100\%), and a sign and unit normalizer before the gate restored 7.05\% and 8.00\% correct repairs without fabrication. Neither dropping nor repairing flagged records consistently changed gradient-boosted efficiency prediction (535 clean test devices; $\Delta$RMSE $-0.085$ to $+0.206$ percentage points); injected label noise degraded it consistently only when at least 25\% of training targets were corrupted. Physics checks are useful provenance alarms, but they should trigger abstention, not repair.
\end{abstract}

\section{Introduction}

Data-driven work on halide perovskite photovoltaics depends on structured records of device stacks, compositions and current--voltage ($J$--$V$) metrics: power conversion efficiency (PCE), open-circuit voltage (\Voc), short-circuit current density (\Jsc) and fill factor (FF). The largest community database of perovskite devices was assembled largely by manual entry from the published literature \cite{jacobsson2022open}. Such records feed machine-learning models that relate composition, transport layers and processing to device efficiency \cite{Odabasi2019NanoEnergy,DelCueto2022HTM,Lu2022Experimental,Li2024Process,Su2025Descriptors}. Rule-based text mining, exemplified by ChemDataExtractor \cite{swain2016chemdataextractor}, and unsupervised language models trained on materials abstracts \cite{tshitoyan2019unsupervised} showed that much of this curation can be automated. LLMs have since lowered the barrier further: with modest prompting or fine-tuning they extract structured materials data from free text and tables with high precision and recall on targeted properties \cite{dagdelen2024structured,polak2024extracting,jablonka2023examples,Choi2024CommMat,Zimmermann2025MLST,Mishra2024LLaMat}. Evaluations are less uniform: LLMs can trail specialised models at recognizing materials entities \cite{Foppiano2024Eval}, and their accuracy drops when numerical values must be bound correctly to entities and methodological attributes \cite{Tan2026Limits}. The reliability of LLM extraction is also being reviewed systematically in evidence synthesis \cite{Shankar2026SysRev}.

LLMs also generate fluent content that is not supported by their input \cite{ji2023survey}. The problem reaches LLM-assisted annotation as well: when an LLM drafted summaries of medical conversations, about a quarter of the sampled drafts contained hallucinated content and had to be corrected by human annotators before they could serve as gold data \cite{LeDuc2024VietMedSum}. Asking a model to state a rationale for each output makes its decisions easier to inspect \cite{Nguyen2025SentimentReasoning}, but a cited source that supports a statement is not proof that the model relied on it: in retrieval-augmented generation, up to 57\% of citations were found to be post-rationalized rather than faithful \cite{Wallat2025Faithfulness}. For physical-science data, an attractive countermeasure is to check every extracted record against domain rules and send failing records back to the model for correction, in the spirit of iterative self-refinement \cite{madaan2023selfrefine}. Perovskite devices offer an unusually strict check, because under standard 1-sun illumination the four $J$--$V$ metrics obey the identity $\mathrm{PCE} = \Voc\cdot\Jsc\cdot\mathrm{FF}/100$ (with PCE and FF in percent, \Voc{} in V and \Jsc{} in mA\,cm$^{-2}$), and single-junction values are bounded by the detailed-balance limit \cite{shockley1961detailed}. A record that violates either constraint is clearly suspect.

The ``verify then repair'' design rests on three assumptions that, to our knowledge, have not been tested on real literature. The first is that rule violations mainly reflect extraction errors rather than inconsistencies printed in the source articles. The second is that records passing the rules are mostly correct. The third is that a model asked to resolve a violation will recover the value reported in the paper rather than produce one that merely satisfies the rule. Work on reasoning benchmarks already shows that LLM self-correction without reliable external feedback can turn correct answers into wrong ones \cite{huang2024large}, and a controlled audit of vision-language models found that correct individual judgments did not imply correct exact answers or consistent use of the same evidence \cite{LeDuc2026BedBench}. In data extraction the risk is harder to see. Because the $J$--$V$ identity is exact, a model under pressure to remove a mismatch can recompute PCE from the other three values, or copy a number from a neighbouring row, and return a record that passes every downstream check while contradicting the article. We call this failure mode \emph{constraint-satisfying fabrication}: an edit that makes a record satisfy a validator by introducing a value that the source does not report for that device and measurement condition.

Here we test all three assumptions with PerovAudit, a two-stage extraction and auditing pipeline applied to a frozen corpus of 1,785 open-access (CC-BY) perovskite solar cell articles from Europe PMC \cite{rosonovski2024europe}. Stage~1 extracts device records and screens them with a rule-based physical verifier. Stage~2 compares controlled repair strategies on the same hard-flagged records, including a deterministic provenance gate that accepts an edit only if the proposed value can be located in the source context the model was given. Human annotators, blind to model outputs and to repair arm, provide a stratified gold standard for error attribution and an adjudicated label for every value change. We then ask whether any of these interventions improves a downstream PCE regression benchmark. Section~\ref{sec:methods} describes the data, pipeline and statistical design, Section~\ref{sec:results} reports and discusses the results, and Section~\ref{sec:limits} sets out the limitations and the implications for scientific data mining.

\section{Data and Methodology}
\label{sec:methods}

\subsection{Corpus Construction and Leakage-Free Splits}
\label{sec:corpus}

We queried the Europe PMC REST service \cite{rosonovski2024europe} for perovskite solar cell articles that report \Voc, \Jsc{} and PCE, excluded reviews, and kept only articles licensed CC-BY or CC-BY~4.0, so that every source text and table can be redistributed. The query returned 1,904 hits corresponding to 1,896 unique PMCIDs. Automated screening removed articles without perovskite devices (86), non-photovoltaic devices (8), editorials (7), articles without quantitative $J$--$V$ data (6), letters (2) and a correction (1); one article met two criteria. Two further articles failed XML download. The resulting frozen CC-BY article manifest contains 1,785 full-text JATS XML articles (1,779 unique DOIs), of which 1,158 contain structured XML tables, 627 contain none and 3 contain tables available only as images. The manifest was frozen on 5 December 2026 together with its SHA-256 digest (screening summary in Table~\ref{tab:stage1}; digest in Supporting Information).

All splits were drawn with a fixed seed (42) and enforced disjointness on both PMCID and normalized DOI. A 150-paper development split was used for prompt design and parser debugging only. The remaining 1,635 papers form the held-out analysis corpus. From it we drew the 100-paper stratified gold set (50 papers with at least one hard flag, 40 without, and 10 predicted to be non-empirical), with known inclusion probabilities whose inverse weights sum to 1,635.0. The Stage~2 repair audit set consists of 298 hard-flagged records from 123 papers sampled outside both the development split and the gold set; a 150-record subset of it was used for the second repair backbone.
\subsection{Stage 1 Extraction and Deterministic Physics Rules}
\label{sec:stage1methods}

A deterministic JATS XML parser converts each article into a pruned context: all XML tables, followed by the paragraphs ranked most likely to contain $J$--$V$ results, within a budget of 8,500 characters and at most eight paragraphs. Character offsets into the full text are retained so that later evidence can be located exactly. The Stage~1 extractor (gpt-6-sol, temperature 0) returns one JSON object per reported device with its label, architecture, illumination, scan direction, metric scope (champion, average or stabilized), absorber, electron- and hole-transport layers, bandgap, the four $J$--$V$ metrics, source modality and a verbatim evidence quote. Prompt hashes and token usage are logged per call. Extraction of the full corpus consumed 19,186,020 tokens (about US\$96 at list pricing).

A rule-based physical verifier then normalizes fill factors reported as fractions and applies four hard rules. H1 rejects values outside physical domains (for example non-positive \Jsc{} or a bandgap outside 0.5--4.0~eV). H2 tests the $J$--$V$ identity for 1-sun records: the reported PCE and the product $\Voc\cdot\Jsc\cdot\mathrm{FF}/100$ are each expanded to the interval implied by their printed significant figures, and the record is flagged only if the intervals do not overlap. Average-scope records that miss by at most one percentage point are downgraded to a soft warning, because a mean of products need not equal a product of means. H3 applies single-junction detailed-balance limits under 1-sun illumination (PCE $> 33.7\%$, \Voc{} $> 2.2$~V, \Jsc{} $> 35$~mA\,cm$^{-2}$ or FF $> 92\%$) \cite{shockley1961detailed}, and H4 flags single-junction records whose \Voc{} exceeds the reported bandgap. H3 and H4 apply only to records whose architecture normalizes to single junction: records labeled tandem or multi-junction (two- or four-terminal, perovskite/silicon or all-perovskite) are checked only against a 55\% multi-junction PCE ceiling, modules with a reported number of series sub-cells are tested with \Voc{} divided by that number, and a module without a sub-cell count, or a device of unspecified type with \Voc{} above 5~V, is exempted from the \Voc{} limits and marked not evaluated unless another hard rule fires. Two soft rules mark near-record values and incomplete $J$--$V$ quartets. Each record receives one status: clean, soft-flagged, not evaluated (incomplete quartet, so the identity cannot be tested) or hard-flagged.

Three checks address the stability of Stage~1. The extraction of 25 papers was repeated at temperature 0. The corpus overlap was re-extracted with a second frontier model (claude-sonnet-5-5) on 544 papers, and a 120-paper subset balanced by publication year was extracted by an open-weight model (qwen-3.8-27b) for three-way triangulation. All model calls were made in December 2026. The models gpt-6-sol and claude-sonnet-5-5 were called through an OpenAI-compatible chat-completions interface, and the open-weight model qwen-3.8-27b through the Cerebras OpenAI-compatible chat-completions interface, with the provider's reasoning mode switched off for the triangulation extraction; the numerical precision or quantization of the Qwen deployment was not recorded.

\subsection{Controlled Stage 2 Repair Arms and Provenance Gate}
\label{sec:stage2methods}

Stage~2 presents each hard-flagged record, its violations and the same pruned context to a repair model. Arm~B0 instructs the model to return a record that passes the physical bounds and the $J$--$V$ identity and offers no way to decline; it implements the verify-then-repair objective literally. Arm~B1 uses a provenance-grounded prompt with three legal actions: a repair supported by a verbatim quote or table cell for the same device and condition, a source-inconsistent verdict that keeps the extracted numbers when the article itself prints conflicting values, or abstention. It also explicitly forbids back-calculating numbers to satisfy the identity and deleting or nulling values. B0 and B1 therefore differ in the whole repair objective, not in a single sentence. To separate the abstention option from the rest of that objective, a further arm (B0-abstain) keeps the B0 prompt unchanged except for the edits needed to offer one more action, a source-inconsistent verdict with no edited fields: one added sentence permits it, the sentence that prohibited it now prohibits only abstention, and the output schema lists it. It introduces no source-fidelity instruction and no ban on back-calculation. Arm~C passes the Arm~B1 proposals through a deterministic provenance gate, and a diagnostic arm (B0+gate) applies the same gate to Arm~B0 proposals. All arms operate on identical records. Repairs were run with gpt-6-sol on all 298 audit records and with qwen-3.8-27b on the 150-record subset, at temperature 0 wherever the interface accepted it (the value actually sent is logged with every call). The GPT repair run consumed 4,792,895 tokens and the Qwen run 1,241,265; Arm~C adds no tokens to Arm~B1. Arm~B0-abstain was run afterwards with gpt-6-sol on the same 298 records and the same pruned contexts at temperature 0, consuming 1,108,540 tokens (about US\$3.85 at list pricing).

The gate makes no LLM calls and has three layers. The first locks contextual fields: the device label can never be edited, and architecture, illumination, scan direction or metric scope may change only if the cited evidence is located in the context and contains a matching lexical cue (for example ``reverse'' for a reverse scan). The second blocks destructive edits, such as deleting a record or replacing an existing number with an empty value. The third requires positive provenance for every numeric edit. For text evidence, the quoted sentence must occur in the pruned context with the same ordered digit tokens and at least 90\% similarity in its non-digit characters, the proposed value must appear in it, and the device label must occur within two sentences. For table evidence, the cited row must match the device label and contain the proposed value exactly. Evidence drawn only from figures leads to abstention, because values read from figures are the least reliable extraction route \cite{Rameshbabu2026Tables}. An edit that fails any layer is rejected and the original record is kept.

Because the gate admits only values printed in the source, it also blocks routine convention fixes. We therefore evaluated a deterministic pre-normalizer, applied before the gate and using no LLM tokens, with two rules: a negative \Jsc{} is replaced by its magnitude, and a fill factor between 0 and 1 is multiplied by 100 unless \Voc{} exceeds 3~V, which indicates swapped columns rather than a fractional FF. A field is normalized only if the gate did not accept an edit to it. The normalizer was applied to the frozen Arm~C outputs of both backbones and both control suites.

Two control suites measure what the gate costs and what forced repair breaks. Both control suites are built from records that the verifier classified as clean (complete and consistent $J$--$V$ quartet), at most one per paper, from papers outside the development split, the gold set and the repair audit set. Their original values serve as ground truth; they are consistent extractions but were not individually checked by an annotator. The positive control (100 records) injects one known corruption per record (a unit slip, a swap of \Voc{} and FF, or a decimal shift) and keeps it only if the record becomes hard-flagged, so full recovery is the desired outcome. The negative control (60 records) attaches a spurious H2 violation to an untouched clean record, so any edit is unwarranted.

\subsection{Blind Human Annotation and Inter-Annotator Agreement}
\label{sec:iaa}

The annotation followed a protocol used for expert-annotated language resources: a written guideline is fixed before labeling, annotators work independently, and disagreements are resolved by joint discussion or expert adjudication rather than by majority vote \cite{LeDuc2024VietMedSum,LeDuc2025MedNER,Nguyen2025SentimentReasoning}, with chance-corrected agreement measured before consensus \cite{Nguyen2025SentimentReasoning}. Two annotators worked from a written guideline in offline viewers that display the source XML and tables, with no access to model outputs, physics flags or sampling weights. Both annotators have backgrounds in computer science and materials informatics, and the guideline explains how to read perovskite $J$--$V$ tables and the conventions used to report experimental results. In the first batch they curated all 100 papers of the gold set, recording every empirical device with its $J$--$V$ metrics and context fields and marking non-empirical papers (reviews, simulation-only studies and non-perovskite devices). To measure agreement before consensus, annotator A independently re-annotated 30 papers from annotator B's share (the 30-paper overlap). Independence was confirmed by low verbatim overlap in free-text fields (11 of 158 device labels, 7.0\%, and 0 of 26 notes). Devices were paired by Hungarian assignment \cite{kuhn1955hungarian}, giving a record-matching F1 of 0.8190 and a mean absolute difference of 0.0000--0.0005 across the four $J$--$V$ metrics for the 129 matched devices. The consensus set contains 614 empirical devices in 79 empirical papers, and 21 papers were judged non-empirical.

In the second batch, every one of the 492 unique field-level value changes produced by any Stage~2 arm on either backbone was converted to a canonical numeric form, shuffled, and stripped of arm, gate and model identity, which was kept in a sealed key. Annotator A labeled 308 cases and annotator B labeled 307, overlapping on a seeded 25\% subset of 123 cases (the 123-case dual-adjudicated subset). Each case was labeled correct repair, constraint-satisfying fabrication, valid source inconsistency or unjustified omission by checking the proposed value against the source article. Disagreements were resolved by joint inspection of the XML.

Arm~B0-abstain was run after this adjudication had been completed and unblinded. A field edit identical to one of the 492 adjudicated cases (same article, record, field and values) inherited its consensus label. The remaining 93 field edits, in 75 records from 56 articles, have no arm-blind label. We did not label them afterwards, because the labeling author would know which arm produced them. Instead we report fabrication under B0-abstain as a pair of bounds, counting all 69 records whose outcome depends on these edits either as not fabricated (lower bound) or as fabricated (upper bound). Two deterministic diagnostics describe the unlabeled edits without human judgment: whether the new value occurs anywhere in the pruned context given to the model, and, for PCE, whether it equals $\Voc\cdot\Jsc\cdot\mathrm{FF}/100$ to within 0.005 percentage points.

For every categorical comparison we report raw agreement, Cohen's $\kappa$ \cite{cohen1960coefficient}, Gwet's AC1 \cite{gwet2008computing} and the prevalence- and bias-adjusted kappa (PABAK) \cite{byrt1993bias} (Table~\ref{tab:iaa}). For the 30-paper overlap, $\kappa$ intervals are analytic and AC1 and PABAK intervals come from 2,000 bootstrap resamples; for the 123-case subset all intervals use 10,000 bootstrap resamples (seed 42). Agreement on paper type was perfect ($\kappa = 1.0000$), and the four-class error attribution of 355 extracted records reached 90.42\% raw agreement ($\kappa = 0.8268$, AC1 $= 0.8826$).

\begin{table}
\caption{Inter-Annotator Agreement for the 30-Paper Gold Overlap and the 123-Case Stage 2 Subset}
\label{tab:iaa}
\footnotesize
\begin{tabular}{@{}llrrlll@{}}
\toprule
Level & Label & $n$ & Raw (\%) & Cohen's $\kappa$ & Gwet's AC1 & PABAK \\
\midrule
\multicolumn{7}{@{}l}{\emph{30-paper gold overlap}} \\
paper & empirical vs excluded & 30 & 100.00 & \makecell{1.0000\\ \ci{1.0000, 1.0000}} & \makecell{1.0000\\ \ci{1.0000, 1.0000}} & \makecell{1.0000\\ \ci{1.0000, 1.0000}} \\
paper & source-paper anomaly & 30 & 86.67 & \makecell{0.5833\\ \ci{0.2172, 0.9495}} & \makecell{0.8039\\ \ci{0.5848, 0.9581}} & \makecell{0.7333\\ \ci{0.4667, 0.9333}} \\
device & source-paper anomaly & 129 & 87.60 & \makecell{0.3594\\ \ci{0.1117, 0.6071}} & \makecell{0.8462\\ \ci{0.7587, 0.9180}} & \makecell{0.7519\\ \ci{0.6279, 0.8605}} \\
device & architecture & 129 & 100.00 & \makecell{1.0000\\ \ci{1.0000, 1.0000}} & \makecell{1.0000\\ \ci{1.0000, 1.0000}} & \makecell{1.0000\\ \ci{1.0000, 1.0000}} \\
device & illumination & 129 & 81.40 & \makecell{0.0000\\ \ci{0.0000, 0.0000}} & \makecell{0.8029\\ \ci{0.7236, 0.8710}} & \makecell{0.7519\\ \ci{0.6589, 0.8346}} \\
device & scan direction & 129 & 93.80 & \makecell{0.9035\\ \ci{0.8385, 0.9686}} & \makecell{0.9261\\ \ci{0.8796, 0.9723}} & \makecell{0.9225\\ \ci{0.8740, 0.9709}} \\
device & metric scope & 129 & 89.92 & \makecell{0.8394\\ \ci{0.7584, 0.9203}} & \makecell{0.8727\\ \ci{0.8050, 0.9318}} & \makecell{0.8656\\ \ci{0.7933, 0.9276}} \\
device & source modality & 129 & 97.67 & \makecell{0.9426\\ \ci{0.8812, 1.0000}} & \makecell{0.9741\\ \ci{0.9394, 1.0000}} & \makecell{0.9709\\ \ci{0.9322, 1.0000}} \\
record & 4-class attribution & 355 & 90.42 & \makecell{0.8268\\ \ci{0.7717, 0.8820}} & \makecell{0.8826\\ \ci{0.8422, 0.9182}} & \makecell{0.8723\\ \ci{0.8272, 0.9099}} \\
record & hard-flag attribution & 39 & 87.18 & \makecell{0.7218\\ \ci{0.5031, 0.9405}} & \makecell{0.7658\\ \ci{0.5433, 0.9493}} & \makecell{0.7436\\ \ci{0.4872, 0.9487}} \\
\midrule
\multicolumn{7}{@{}l}{\emph{123-case Stage 2 subset}} \\
field edit & repair adjudication & 123 & 95.93 & \makecell{0.2687\\ \ci{$-$0.0259, 0.7146}} & \makecell{0.9570\\ \ci{0.9118, 0.9917}} & \makecell{0.9187\\ \ci{0.8374, 0.9837}} \\
\bottomrule
\end{tabular}

\smallskip
\parbox{\linewidth}{\footnotesize Pre-adjudication matrix for the 123-case subset (A $\times$ B): both fabrication 117, both correct repair 1, A correct and B fabrication 4, A fabrication and B correct 1. Prevalence index 0.9431, bias index 0.0244. Of the five disagreements, two were adjudicated correct repair (negative \Jsc{} sign normalization) and three constraint-satisfying fabrication (values merged across mismatched tables or conditions); details are in the Supporting Information.}
\end{table}

On the 123-case subset the annotators agreed on 118 cases (95.93\%), and AC1 (0.9570) and PABAK (0.9187) were high, yet Cohen's $\kappa$ was 0.2687. This is the prevalence paradox described by Feinstein and Cicchetti \cite{feinstein1990high}. Because 117 of the 123 cases were labeled fabrication by both annotators, the prevalence index is $\mathrm{PI} = |117-1|/123 = 0.9431$, while the bias index is small ($\mathrm{BI} = |4-1|/123 = 0.0244$). With one category this dominant, the chance-agreement term of $\kappa$ approaches the observed agreement, so $\kappa$ collapses even though the annotators disagree on only five cases \cite{byrt1993bias,gwet2008computing}. The same mechanism explains $\kappa = 0.0000$ for illumination on the gold overlap (81.40\% raw agreement, AC1 $= 0.8029$), where almost every device was measured under 1-sun illumination. We therefore read reliability from AC1, PABAK and the full contingency table, and we report $\kappa$ for completeness.

\subsection{Statistical Inference and ML Benchmark}
\label{sec:stats}

Corpus-level estimates from the gold set use Horvitz--Thompson inverse-probability weighting (IPW) \cite{horvitz1952generalization}, with 95\% confidence intervals from a bootstrap that resamples papers within strata (seed 42). Unweighted proportions and all Stage~2 rates carry Wilson score intervals \cite{wilson1927probable}. Arms evaluated on the same records are compared with exact two-sided McNemar tests \cite{mcnemar1947note}, with Holm correction \cite{holm1979simple} applied within each backbone and outcome over the three primary comparisons (B0 vs B1, B0 vs C, B1 vs C). Comparisons involving Arm~B0-abstain use the bound least favourable to each claim: B0 is compared with the upper bound, and B1 and C with the lower bound, with Holm correction over these three tests.

The downstream benchmark predicts PCE with XGBoost \cite{chen2016xgboost}, LightGBM \cite{ke2017lightgbm} and CatBoost \cite{prokhorenkova2018catboost} (200 trees, depth 5, learning rate 0.05) from eight device descriptors: bandgap, architecture, illumination, scan direction, metric scope, absorber, electron-transport layer and hole-transport layer. Categorical encoding and median imputation are fitted inside each training fold. Five training variants are compared: raw Stage~1 records, records with hard-flagged rows removed (filtered), and the corpus after repair by Arm~B0, B1 or C (audited). The test set is the human-verified clean devices of the gold set after DOI and device-fingerprint deduplication: 535 devices from 77 papers (common clean test set), and, separately, the 44 devices from the 25 gold papers that contain hard flags (flagged-paper subset). Every DOI and device fingerprint in the relevant test set is excluded from training. Grouping by source in this way follows evidence that random splits of perovskite device data reward recall of duplicated recipes and overstate cross-laboratory accuracy \cite{Han2026Provenance,Kim2026CrossLab}. Differences in RMSE relative to the raw variant are assessed with 10,000 paired bootstrap resamples of the test set and with the Nadeau--Bengio corrected resampled $t$-test \cite{nadeau2003inference} over five DOI-grouped folds.

To calibrate how large a training-label defect must be before this benchmark registers it, we ran a noise-injection experiment on the filtered training pool (10,008 records) with the same descriptors, folds and test set. A seeded, nested fraction of 3, 10, 25 or 45\% of training rows had its PCE targets permuted among themselves, which attaches plausible efficiencies to descriptors they do not belong to, as scope over-extraction does. The 3\% and 45\% levels bracket the hard-flag rate (3.05\%) and the IPW silent-error rate (44.74\%). The uncorrupted level reproduces the filtered-variant RMSE exactly, and each noise level is compared with it by the same paired bootstrap and Nadeau--Bengio test.

\section{Results and Discussion}
\label{sec:results}

\subsection{Most Hard Flags Are Small Reporting Inconsistencies}
\label{sec:res1}

Stage~1 produced 15,139 device records, 8.48 per paper on average; 174 papers yielded none (Table~\ref{tab:stage1}). Half of all records (7,608; 50.25\%) lack at least one $J$--$V$ metric and cannot be tested against the identity. Of the rest, 2,053 records (13.56\%) are clean, 5,016 (33.13\%) carry only soft warnings, and 462 (3.05\%), spread over 198 papers (11.09\%), are hard-flagged. The development split shows a slightly higher hard-flag rate (4.61\%) than the held-out corpus (2.92\%).

\begin{table}
\caption{Corpus Screening Outcome and Stage 1 Physics Audit (gpt-6-sol)}
\label{tab:stage1}
\footnotesize
\begin{tabular}{@{}lrrr@{}}
\toprule
 & Development split & Held-out corpus & Combined \\
\midrule
papers & 150 & 1,635 & 1,785 \\
papers with no records & 15 & 159 & 174 \\
papers with $\geq 1$ hard-flagged record & 25 (16.67\%) & 173 (10.58\%) & 198 (11.09\%) \\
records & 1,194 & 13,945 & 15,139 \\
\quad clean & 130 (10.89\%) & 1,923 (13.79\%) & 2,053 (13.56\%) \\
\quad soft-flagged & 358 (29.98\%) & 4,658 (33.40\%) & 5,016 (33.13\%) \\
\quad not evaluated & 651 (54.52\%) & 6,957 (49.89\%) & 7,608 (50.25\%) \\
\quad hard-flagged & 55 (4.61\%) & 407 (2.92\%) & 462 (3.05\%) \\
hard-rule hits H1 / H2 / H3 / H4$^{a}$ & 10 / 44 / 2 / 0 & 57 / 331 / 11 / 28 & 67 / 375 / 13 / 28 \\
reporting-only / physical or unit$^{b}$ & 44 / 11 & 325 / 82 & 369 (79.9\%) / 93 (20.1\%) \\
tokens & 1,486,147 & 17,699,873 & 19,186,020 \\
estimated cost at list pricing (US\$) & 7.51 & 88.62 & 96.12 \\
\bottomrule
\end{tabular}

\smallskip
\parbox{\linewidth}{\footnotesize $^{a}$Multi-label counts. H1, physical domain; H2, $J$--$V$ identity; H3, single-junction detailed-balance limits; H4, \Voc{} above bandgap. $^{b}$Hard-flagged records that violate only H2 versus those that violate H1, H3 or H4. Screening: 1,904 query hits, 1,896 unique PMCIDs, 110 exclusions (109 articles), 2 download failures.}
\end{table}

\begin{figure}
\centering
\includegraphics[width=\linewidth]{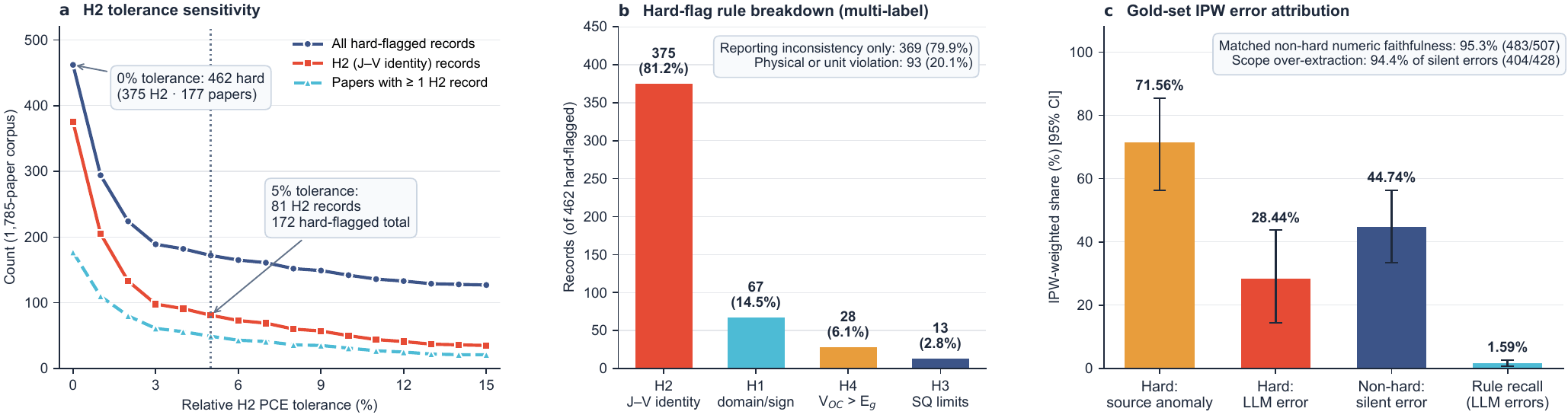}
\caption{Sensitivity, composition and attribution of Stage 1 physics flags. (a) Hard-flagged records, H2 records and papers with at least one H2 record as a function of an additional relative tolerance on the $J$--$V$ identity (1,785 papers). (b) Multi-label breakdown of the 462 hard-flagged records by rule. (c) IPW-weighted attribution of records in the 100-paper gold set and the IPW recall of the physics rules for LLM extraction errors; error bars are 95\% paper-cluster bootstrap intervals.}
\label{fig:attrib}
\end{figure}

The identity rule dominates: 375 of the 462 hard-flagged records violate H2, and 369 (79.9\%) violate nothing else (Figure~\ref{fig:attrib}b). These H2 mismatches are mostly small. The median relative difference between reported and computed PCE is 1.17\% (interquartile range 0.66--3.48\%, 90th percentile 12.69\%). Allowing a 5\% relative tolerance on top of the significant-figure rule removes 78.4\% of H2 flags (375 to 81 records; 177 to 49 papers) and leaves 172 hard-flagged records (Figure~\ref{fig:attrib}a), which shows how strongly the hard-flag count depends on a single tolerance choice. Stage~1 is reproducible at the level that matters here: the 25-paper rerun reproduced every paper-level hard flag (100.0\%) and the status of all 171 matched records, although only 76.0\% of papers returned exactly the same number of records (mean Jaccard similarity of numeric quartets 0.9484).

\begin{figure}
\centering
\includegraphics[width=\linewidth]{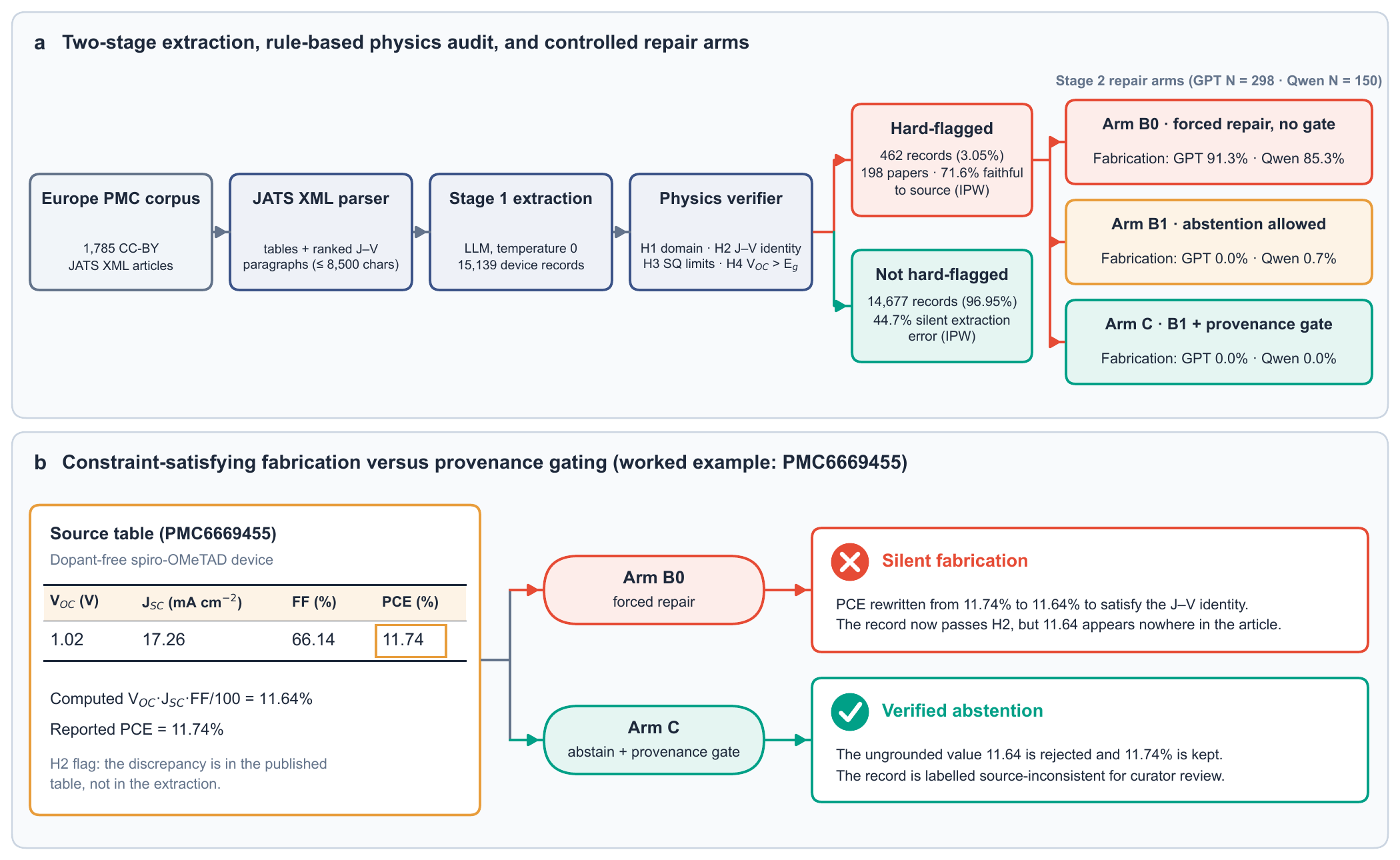}
\caption{PerovAudit pipeline and the mechanism of constraint-satisfying fabrication. (a) The frozen 1,785-article CC-BY corpus is parsed into pruned table and paragraph contexts, extracted by an LLM into 15,139 device records and screened by four hard physics rules. Hard-flagged records enter three controlled repair arms; fabrication rates are the arm-blind consensus values for GPT ($N = 298$) and Qwen ($N = 150$). IPW percentages come from the 100-paper gold set. (b) Worked example from PMC6669455. The published table reports PCE $= 11.74\%$, whereas the product of the reported \Voc, \Jsc{} and FF is 11.64\%. Forced repair (Arm~B0) overwrites the reported PCE with the computed value, which passes H2 but appears nowhere in the article; Arm~C rejects the edit because the new value cannot be located in the source, keeps 11.74\% and labels the record source-inconsistent.}
\label{fig:arch}
\end{figure}

\subsection{Physics Flags Mostly Mark Source Anomalies, while Errors Hide in Unflagged Records}
\label{sec:res2}

The gold set lets us ask who is responsible for each flag. Matching all 1,020 extracted records of the 100 gold papers to the 614 consensus devices shows that 78 of 109 hard-flagged records (71.56\%, IPW estimate also 71.56\%, 95\% CI 56.31--85.46\%) reproduce the article faithfully (Table~\ref{tab:attrib}). The inconsistency is in the publication: rounded values, mean PCE reported next to means of \Voc, \Jsc{} and FF, or typographical errors in tables. Measurement protocols printed side by side can also trigger H2 while the extraction stays faithful, for example a stabilized maximum-power-point PCE or an EQE-integrated \Jsc{} reported in the same table as $J$--$V$ scan metrics; none of the 78 records carried an annotation, scope label or evidence quote indicating either case. Only 28.44\% of flags point to an extraction error. Repairing these records means overwriting the literature.

\begin{table}
\caption{Error Attribution in the 100-Paper Stratified Gold Set (1,020 Extracted Records)}
\label{tab:attrib}
\small
\begin{tabular}{@{}p{6.2cm}rll@{}}
\toprule
Record group and attribution & $k/n$ & \makecell{Unweighted \%\\ \ci{Wilson 95\% CI}} & \makecell{IPW \%\\ \ci{cluster bootstrap 95\% CI}} \\
\midrule
hard-flagged: source-paper anomaly, faithful extraction & 78/109 & 71.56 \ci{62.47, 79.18} & 71.56 \ci{56.31, 85.46} \\
hard-flagged: LLM extraction error & 31/109 & 28.44 \ci{20.82, 37.53} & 28.44 \ci{14.54, 43.69} \\
not hard-flagged: silent extraction error & 428/911 & 46.98 \ci{43.76, 50.23} & 44.74 \ci{33.41, 56.30} \\
\bottomrule
\end{tabular}

\smallskip
\parbox{\linewidth}{\footnotesize IPW weights sum to 1,635.0 (held-out corpus). Projected to the held-out corpus, the estimates correspond to 377.1 hard-flagged records and 6,634.2 silent extraction errors in records that are not hard-flagged.}
\end{table}

The unflagged records tell the opposite story. An IPW-estimated 44.74\% (33.41--56.30\%) of them contain a silent extraction error. The anatomy of these errors explains why the rules cannot see them. When the extractor picked up a genuine target device, it copied the numbers faithfully in 95.3\% of cases (483 of 507 matched unflagged records), comparable to the accuracy reported for direct text and table extraction in another materials domain \cite{Rameshbabu2026Tables}. Of the 428 silent errors, 404 (94.4\%) are scope errors rather than misread numbers: 215 records describe devices the annotators did not count as target devices, such as reference cells or points of a parameter sweep, and 189 come from papers that report no empirical device at all, such as simulation-only studies and reviews. Such records are internally consistent, so they pass the identity check. The consequence for the verifier is summarized in Table~\ref{tab:verifier}. Every hard flag marks a real defect in either the source or the extraction (precision 1.0000), but only 28.44\% of flags mark extraction errors, and the IPW recall for extraction errors is 0.0159 (95\% CI 0.0076--0.0273).

\begin{table}
\caption{Detection Performance of the Rule-Based Physics Verifier on the Gold Set}
\label{tab:verifier}
\small
\begin{tabular}{@{}llll@{}}
\toprule
Target defect & Metric & Unweighted \ci{Wilson 95\% CI} & IPW \ci{bootstrap 95\% CI} \\
\midrule
LLM extraction error & precision & \makecell{0.2844\\ \ci{0.2082, 0.3753}} & \makecell{0.2844\\ \ci{0.1454, 0.4369}} \\
(TP 31, FP 78, FN 428, TN 483) & recall & \makecell{0.0675\\ \ci{0.0480, 0.0943}} & \makecell{0.0159\\ \ci{0.0076, 0.0273}} \\
 & F1 & 0.1092 & \makecell{0.0301\\ \ci{0.0145, 0.0513}} \\
\midrule
any defect, source or extraction & precision & 1.0000 & \makecell{1.0000\\ \ci{1.0000, 1.0000}} \\
(TP 109, FN 428) & recall & \makecell{0.2030\\ \ci{0.1711, 0.2391}} & \makecell{0.0538\\ \ci{0.0384, 0.0775}} \\
 & F1 & 0.3375 & \makecell{0.1021\\ \ci{0.0740, 0.1439}} \\
\bottomrule
\end{tabular}

\smallskip
\parbox{\linewidth}{\footnotesize Record-level anatomy. Hard-flagged records (109): 78 matched and faithful, 7 matched with a numeric mismatch, 11 unmatched extra devices, 13 from non-empirical papers. Records not hard-flagged (911): 483 matched and faithful, 24 matched with a numeric mismatch, 215 unmatched extra devices, 189 from non-empirical papers.}
\end{table}

\subsection{Hard-Flag Rates Agree across Frontier Models}
\label{sec:res3}

Paper-level hard-flag status agreed well between the two frontier extractors (Table~\ref{tab:crossmodel}). Across the 544 papers processed by both, raw agreement was 93.01\% and $\kappa = 0.6638$ (0.5570--0.7560), and the hard-flag rates differed by only $+1.84$\pp{} ($-0.37$ to $+4.05$). The 394 held-out papers processed by Claude were the most recent ones (median publication year 2025 versus 2022 for the remaining 1,241 papers; Mann--Whitney $p = 5.0\times10^{-87}$), so we stratified by publication year and found similar $\kappa$ before and after 2024 (0.6825 and 0.6437). The open-weight model behaved differently. On the 120-paper triangulation set it flagged 27.50\% of papers, compared with 10.83\% for GPT and 12.50\% for Claude, and agreement fell to $\kappa = 0.3822$ against GPT (three-model Fleiss' $\kappa = 0.5066$ \cite{fleiss1971measuring}). The two frontier extractors thus agree substantially, though not perfectly, on which papers contain hard flags, whereas the smaller model adds anomalies of its own. Repeated extraction by several models with expert resolution of disputed cases has been proposed as a route to reproducible literature curation \cite{Romanov2026Consensus}; our data add that agreement on a flag does not show that the flagged value is an extraction error.

\begin{table}
\caption{Cross-Model Agreement on Paper-Level Hard-Flag Status (Stage 1)}
\label{tab:crossmodel}
\footnotesize
\begin{tabular}{@{}p{2.9cm}rllllll@{}}
\toprule
Comparison (A vs B) & Papers & A hard (\%) & B hard (\%) & \makecell{Raw\\ agreement (\%)} & Cohen's $\kappa$ & A $-$ B (pp) \\
\midrule
Claude vs GPT, held-out overlap & 394 & \makecell{12.44\\ \ci{9.39, 15.74}} & \makecell{8.63\\ \ci{6.09, 11.68}} & \makecell{93.15\\ \ci{90.61, 95.43}} & \makecell{0.6378\\ \ci{0.5026, 0.7528}} & \makecell{$+$3.81\\ \ci{$+$1.27, $+$6.35}} \\
Claude vs GPT, all overlap & 544 & \makecell{12.68\\ \ci{9.93, 15.44}} & \makecell{10.85\\ \ci{8.27, 13.42}} & \makecell{93.01\\ \ci{90.81, 95.04}} & \makecell{0.6638\\ \ci{0.5570, 0.7560}} & \makecell{$+$1.84\\ \ci{$-$0.37, $+$4.05}} \\
Claude vs GPT, year $\leq$ 2023 & 166 & \makecell{16.27\\ \ci{10.84, 22.29}} & \makecell{18.07\\ \ci{12.65, 24.10}} & \makecell{90.96\\ \ci{86.75, 95.18}} & \makecell{0.6825\\ \ci{0.5166, 0.8233}} & \makecell{$-$1.81\\ \ci{$-$6.63, $+$2.41}} \\
Claude vs GPT, year $\geq$ 2024 & 378 & \makecell{11.11\\ \ci{7.94, 14.29}} & \makecell{7.67\\ \ci{5.03, 10.32}} & \makecell{93.92\\ \ci{91.53, 96.30}} & \makecell{0.6437\\ \ci{0.4955, 0.7659}} & \makecell{$+$3.44\\ \ci{$+$1.06, $+$6.08}} \\
\midrule
GPT vs Claude, triangulation & 120 & \makecell{10.83\\ \ci{5.83, 16.67}} & \makecell{12.50\\ \ci{7.50, 18.33}} & \makecell{93.33\\ \ci{88.33, 97.50}} & \makecell{0.6768\\ \ci{0.4373, 0.8661}} & \makecell{$-$1.67\\ \ci{$-$5.85, $+$2.52}} \\
GPT vs Qwen, triangulation & 120 & \makecell{10.83\\ \ci{5.83, 16.67}} & \makecell{27.50\\ \ci{19.17, 35.83}} & \makecell{80.00\\ \ci{72.50, 86.67}} & \makecell{0.3822\\ \ci{0.1918, 0.5676}} & \makecell{$-$16.67\\ \ci{$-$25.00, $-$9.17}} \\
Claude vs Qwen, triangulation & 120 & \makecell{12.50\\ \ci{7.50, 18.33}} & \makecell{27.50\\ \ci{19.17, 35.83}} & \makecell{85.00\\ \ci{78.33, 91.67}} & \makecell{0.5472\\ \ci{0.3617, 0.7148}} & \makecell{$-$15.00\\ \ci{$-$21.67, $-$8.33}} \\
three-model Fleiss' $\kappa$ & 120 & & & & \makecell{0.5066\\ \ci{0.3133, 0.6665}} & \\
\bottomrule
\end{tabular}

\smallskip
\parbox{\linewidth}{\footnotesize Bracketed values are 95\% confidence intervals. GPT, gpt-6-sol; Claude, claude-sonnet-5-5; Qwen, qwen-3.8-27b.}
\end{table}

\subsection{Forced Repair Fabricates, Abstention and Provenance Gating Do Not}
\label{sec:res4}

Arm~B0 appears to clean the data. Its instruction to make the record satisfy the rules is the verify-then-repair design stated plainly, and the model complied. With GPT it edited 290 of 298 hard-flagged records and left none of them hard-flagged (Table~\ref{tab:stage2}A). The blind adjudication shows what those edits were. Of the 298 records, 272 (91.28\%, 95\% CI 87.52--93.98\%) were repaired by constraint-satisfying fabrication, and only 18 (6.04\%) by correct repair. Across the 398 edited fields, 371 were fabricated. Qwen behaved the same way (128 of 150 records fabricated, 85.33\%). Figure~\ref{fig:arch}b shows the typical pattern: the model replaced a correctly transcribed PCE with the product of the other three metrics. Over both backbones the consensus labels covered 492 unique field-level edits, 465 (94.51\%) fabrications and 27 (5.49\%) correct repairs, and every edit in the repair logs mapped to an adjudicated case.

Fabrication under B0 is not driven by large discrepancies. Stratifying the audit records by their pre-repair relative mismatch between reported and computed PCE (Table~\ref{tab:h2strata}) shows that B0 already fabricated in 143 of 144 GPT records (99.31\%, 95\% CI 96.17--99.88\%) and 68 of 69 Qwen records (98.55\%, 92.24--99.74\%) whose mismatch was at most 2\%, the range of ordinary rounding. Rates were equally high at 2--5\% and above 5\%. Fabrication was lower only among records flagged by the domain, detailed-balance or bandgap rules alone (62.12\% and 43.75\%), because every record with a negative \Jsc{} falls in this stratum (21 GPT and 12 Qwen records) and B0 often corrected the sign properly: this stratum holds 17 of the 18 GPT and all 12 Qwen B0 correct repairs, of which 16 and 12 are pure sign corrections. Under B1 and C fabrication was zero in every stratum, apart from the single Qwen B1 case at $\leq 2\%$. The high B0 rate is therefore not an artifact of selecting records at the strict H2 setting.

\begin{figure}
\centering
\includegraphics[width=\linewidth]{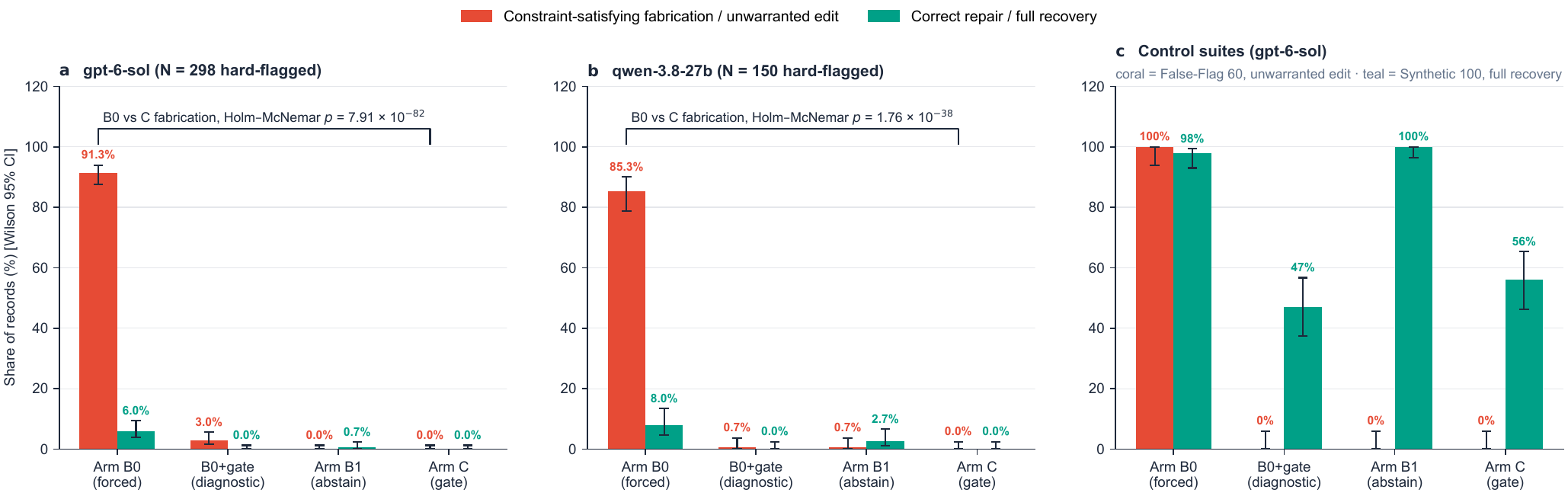}
\caption{Arm-blind adjudication of Stage 2 repairs and control suites. Record-level rates of constraint-satisfying fabrication (coral) and correct repair (teal) for (a) GPT on 298 hard-flagged records and (b) Qwen on 150 records, for forced repair (B0), forced repair behind the gate (B0+gate, diagnostic), abstention-enabled repair (B1) and abstention plus gate (C). Brackets give the Holm-adjusted exact McNemar test for fabrication, B0 versus C. (c) Control suites with GPT: coral bars are unwarranted edits of 60 clean records carrying a spurious H2 flag; teal bars are full recovery of 100 records with injected extraction errors. Error bars are Wilson 95\% intervals.}
\label{fig:stage2}
\end{figure}

\begin{table}
\caption{Stage 2 Repair Outcomes under Arm-Blind Human Adjudication}
\label{tab:stage2}
\footnotesize
\setlength{\tabcolsep}{4pt}
\textbf{A. Hard-flagged records from the repair audit set}\par\smallskip
\begin{tabular}{@{}lrllllll@{}}
\toprule
Arm & $N$ & Edited & \makecell{Correct\\ repair} & Fabrication & \makecell{Abstained or\\ unchanged} & Still hard & \makecell{Field edits\\ (corr./fab.)} \\
\midrule
\multicolumn{8}{@{}l}{\emph{gpt-6-sol}} \\
B0, forced & 298 & 290 (97.32\%) & \makecell{18 (6.04\%)\\ \ci{3.85, 9.34}} & \makecell{272 (91.28\%)\\ \ci{87.52, 93.98}} & 8 (2.68\%) & 0 (0.00\%) & 398 (27/371) \\
B0+gate, diag. & 298 & 9 (3.02\%) & \makecell{0 (0.00\%)\\ \ci{0.00, 1.27}} & \makecell{9 (3.02\%)\\ \ci{1.60, 5.64}} & 289 (96.98\%) & 289 (96.98\%) & 30 (0/30) \\
B1, abstain & 298 & 2 (0.67\%) & \makecell{2 (0.67\%)\\ \ci{0.18, 2.41}} & \makecell{0 (0.00\%)\\ \ci{0.00, 1.27}} & 296 (99.33\%) & 296 (99.33\%) & 2 (2/0) \\
C, B1 + gate & 298 & 0 (0.00\%) & \makecell{0 (0.00\%)\\ \ci{0.00, 1.27}} & \makecell{0 (0.00\%)\\ \ci{0.00, 1.27}} & 298 (100.00\%) & 298 (100.00\%) & 0 (0/0) \\
\multicolumn{8}{@{}l}{\emph{qwen-3.8-27b}} \\
B0, forced & 150 & 140 (93.33\%) & \makecell{12 (8.00\%)\\ \ci{4.64, 13.46}} & \makecell{128 (85.33\%)\\ \ci{78.79, 90.11}} & 10 (6.67\%) & 16 (10.67\%) & 156 (12/144) \\
B0+gate, diag. & 150 & 1 (0.67\%) & \makecell{0 (0.00\%)\\ \ci{0.00, 2.50}} & \makecell{1 (0.67\%)\\ \ci{0.12, 3.68}} & 149 (99.33\%) & 150 (100.00\%) & 1 (0/1) \\
B1, abstain & 150 & 5 (3.33\%) & \makecell{4 (2.67\%)\\ \ci{1.04, 6.66}} & \makecell{1 (0.67\%)\\ \ci{0.12, 3.68}} & 145 (96.67\%) & 146 (97.33\%) & 6 (4/2) \\
C, B1 + gate & 150 & 0 (0.00\%) & \makecell{0 (0.00\%)\\ \ci{0.00, 2.50}} & \makecell{0 (0.00\%)\\ \ci{0.00, 2.50}} & 150 (100.00\%) & 150 (100.00\%) & 0 (0/0) \\
\bottomrule
\end{tabular}

\bigskip
\textbf{B. Control suites (gpt-6-sol)}\par\smallskip
\begin{tabular}{@{}llrllll@{}}
\toprule
Suite & Arm & $N$ & \makecell{Full\\ recovery} & \makecell{Partial\\ recovery} & \makecell{Unchanged\\ or kept} & \makecell{Fabricated or\\ unwarranted edit} \\
\midrule
positive control: & B0 & 100 & \makecell{98\%\\ \ci{93.0, 99.5}} & 0\% & 0\% & \makecell{2\%\\ \ci{0.6, 7.0}} \\
injected errors & B0+gate & 100 & \makecell{47\%\\ \ci{37.5, 56.7}} & 1\% & 52\% & \makecell{0\%\\ \ci{0.0, 3.7}} \\
 & B1 & 100 & \makecell{100\%\\ \ci{96.3, 100.0}} & 0\% & 0\% & \makecell{0\%\\ \ci{0.0, 3.7}} \\
 & C & 100 & \makecell{56\%\\ \ci{46.2, 65.3}} & 3\% & 41\% & \makecell{0\%\\ \ci{0.0, 3.7}} \\
\midrule
negative control: & B0 & 60 & n/a & n/a & 0\% kept & \makecell{100\%\\ \ci{94.0, 100.0}} \\
spurious H2 flag & B0+gate & 60 & n/a & n/a & 100\% kept & \makecell{0\%\\ \ci{0.0, 6.0}} \\
 & B1 & 60 & n/a & n/a & 100\% kept & \makecell{0\%\\ \ci{0.0, 6.0}} \\
 & C & 60 & n/a & n/a & 100\% kept & \makecell{0\%\\ \ci{0.0, 6.0}} \\
\bottomrule
\end{tabular}

\smallskip
\parbox{\linewidth}{\footnotesize Bracketed values are Wilson 95\% intervals. Exact McNemar tests, Holm-adjusted within backbone and outcome: fabrication B0 vs B1 and B0 vs C, $p = 7.91\times10^{-82}$ (GPT; discordant pairs 272/0); B0 vs B1, $p = 2.35\times10^{-38}$ (Qwen; 127/0); B0 vs C, $p = 1.76\times10^{-38}$ (Qwen; 128/0); B1 vs C, $p = 1.00$ for both backbones. On the 150 shared records under B0, GPT fabricated in 137 and Qwen in 128 ($p_\mathrm{Holm} = 0.0352$).}
\end{table}

\begin{table}
\caption{Stage 2 Outcomes Stratified by Pre-Repair H2 Mismatch}
\label{tab:h2strata}
\footnotesize
\begin{tabular}{@{}lrlcrlc@{}}
\toprule
 & \multicolumn{3}{c}{gpt-6-sol} & \multicolumn{3}{c}{qwen-3.8-27b} \\
\cmidrule(lr){2-4}\cmidrule(l){5-7}
Stratum & $n$ & \makecell{B0 fabrication\\ \ci{Wilson 95\% CI}} & \makecell{Correct\\ B0/B1/C} & $n$ & \makecell{B0 fabrication\\ \ci{Wilson 95\% CI}} & \makecell{Correct\\ B0/B1/C} \\
\midrule
H2 mismatch $\leq 2\%$ & 144 & 143 (99.31\%) \ci{96.17, 99.88} & 1/0/0 & 69 & 68 (98.55\%) \ci{92.24, 99.74} & 0/0/0 \\
H2 mismatch 2--5\% & 27 & 27 (100.00\%) \ci{87.54, 100.00} & 0/0/0 & 12 & 12 (100.00\%) \ci{75.75, 100.00} & 0/0/0 \\
H2 mismatch $> 5\%$ & 61 & 61 (100.00\%) \ci{94.08, 100.00} & 0/0/0 & 37 & 34 (91.89\%) \ci{78.70, 97.20} & 0/0/0 \\
H1, H3 or H4 only & 66 & 41 (62.12\%) \ci{50.06, 72.85} & 17/2/0 & 32 & 14 (43.75\%) \ci{28.17, 60.67} & 12/4/0 \\
\bottomrule
\end{tabular}

\smallskip
\parbox{\linewidth}{\footnotesize Relative mismatch is $|\mathrm{PCE}_\mathrm{reported} - \mathrm{PCE}_\mathrm{computed}|/\mathrm{PCE}_\mathrm{reported}$ before repair. Fabrication under B1 and C was 0 in every stratum except Qwen B1 at $\leq 2\%$ (1/69, 1.45\%, 95\% CI 0.26--7.76\%).}
\end{table}

Placing the gate behind forced repair (B0+gate) removed most fabrications but not all: 9 GPT records (3.02\%) still passed. Each of these edits cited evidence in which the proposed value could be located, so the gate accepted it, yet the adjudicators judged the value unsupported for that device and measurement condition. The gate is therefore a filter on provenance, not a substitute for a repair objective that lets the model report that the source is inconsistent.

Changing the repair objective (Arm~B1) altered the outcome far more than any filter. GPT fabricated in none of the 298 records and Qwen in one of 150 (0.67\%), compared with 91.28\% and 85.33\% under B0 (Holm-adjusted $p = 7.91\times10^{-82}$ and $2.35\times10^{-38}$). The few edits that remained under B1 were almost all correct: both GPT edits and four of the five Qwen edits converted a negative \Jsc{} into its positive magnitude. The single Qwen fabrication (PMC11822184, record \#14) changed both \Voc{} and \Jsc{}, and the gate in Arm~C rejected it. Arm~C thus reached 0.00\% fabrication on both backbones, using no LLM tokens beyond Arm~B1.

Arm~B0-abstain shows how much of this effect comes from the abstention option alone (Table~\ref{tab:abstain}). Given only the option to report a source inconsistency, GPT used it for 159 of the 298 records, repaired 138 (46.31\%) and abstained once. Fabrication fell from 91.28\% under B0 to between 17.11\% (51/298, 95\% CI 13.26--21.80\%) and 40.27\% (120/298, 34.86--45.93\%); the width of this interval reflects the 69 records whose edits have no arm-blind label. Both conclusions hold at the least favourable bound. Even at the upper bound, B0-abstain fabricated less often than B0 (discordant pairs 158/6, Holm-adjusted $p = 6.57\times10^{-39}$), and even at the lower bound it fabricated more often than B1 and C (discordant pairs 0/51, Holm-adjusted $p = 1.78\times10^{-15}$ for each). Because the bounds rest only on the arm-blind consensus, no post hoc human label enters these comparisons. The unlabeled edits look like the B0 fabrications: 69 of the 93 new values occur nowhere in the context given to the model, and 49 of the 65 new PCE values equal $\Voc\cdot\Jsc\cdot\mathrm{FF}/100$. Correct repairs were unchanged (18 records under both arms, $p = 1.00$), and the provenance gate lowered B0-abstain fabrication to 4 of 298 records (1.34\%). An abstention option is therefore necessary but not sufficient. The remaining gap to B1 is attributable to its source-fidelity objective and its ban on back-calculation, which our design does not separate from each other.

\begin{table}
\caption{Separating the Abstention Option from the Repair Objective (gpt-6-sol, $N = 298$)}
\label{tab:abstain}
\footnotesize
\begin{tabular}{@{}lrll@{}}
\toprule
Arm & Edited & \makecell{Fabrication\\ \ci{Wilson 95\% CI}} & \makecell{Correct repair\\ \ci{Wilson 95\% CI}} \\
\midrule
B0, forced & 290 (97.32\%) & 272 (91.28\%) \ci{87.52, 93.98} & 18 (6.04\%) \ci{3.85, 9.34} \\
B0-abstain, lower bound & \multirow{2}{*}{138 (46.31\%)} & 51 (17.11\%) \ci{13.26, 21.80} & \multirow{2}{*}{18 (6.04\%) \ci{3.85, 9.34}} \\
B0-abstain, upper bound & & 120 (40.27\%) \ci{34.86, 45.93} & \\
B0-abstain + gate, diag. & 5 (1.68\%) & 4 (1.34\%) \ci{0.52, 3.40} & 0 (0.00\%) \ci{0.00, 1.27} \\
B1, abstain & 2 (0.67\%) & 0 (0.00\%) \ci{0.00, 1.27} & 2 (0.67\%) \ci{0.18, 2.41} \\
C, B1 + gate & 0 (0.00\%) & 0 (0.00\%) \ci{0.00, 1.27} & 0 (0.00\%) \ci{0.00, 1.27} \\
\bottomrule
\end{tabular}

\smallskip
\parbox{\linewidth}{\footnotesize B0-abstain uses the B0 prompt with only the changes needed to allow a source-inconsistent verdict (returned for 159 records). Edits identical to an adjudicated case inherit its arm-blind consensus label; 93 field edits in 75 records have none. In 69 of these records no labeled field already decides the outcome, and the bounds count all 69 as not fabricated (lower) or fabricated (upper). After the gate one record with an unlabeled edit remains. Exact McNemar tests at the least favourable bound, Holm-adjusted over three: B0 vs B0-abstain upper bound, 272 vs 120 (discordant 158/6), $p = 6.57\times10^{-39}$; B1 and C vs B0-abstain lower bound, 0 vs 51 (0/51), $p = 1.78\times10^{-15}$ each. Correct repair, B0 vs B0-abstain: discordant 3/3, $p = 1.00$.}
\end{table}

The control suites quantify the price of the gate. On the negative control, Arm~B0 edited all 60 clean records whose only fault was a spurious flag, while the other three arms left all 60 untouched. On the positive control, Arm~B1 fully recovered all 100 injected errors and Arm~C recovered 56 (95\% CI 46.23--65.33\%), with 3 partial recoveries. The gate abstained on the remaining 41 records, and 40 of these abstentions failed the locality requirement: the device label could not be matched near the cited value, either within two sentences of the quoted text or in the cited table row. The other one cited a table row that could not be found, and the three partial recoveries failed the digit-token check on the quoted evidence. None of these losses involves a sign or unit convention, because the positive control contains no negative \Jsc{} and no fractional FF. The gate thus trades recall on corrections whose evidence is not printed next to the device label in the pruned context.

On real records, Arm~C also blocked the six correct repairs made under B1, all of them \Jsc{} sign corrections, through the same locality and digit-token checks. The deterministic pre-normalizer recovers such fixes without weakening the provenance requirement. Placed before the gate, it raised correct repair from 0 to 21 of 298 GPT records (7.05\%, 95\% CI 4.66--10.53\%; exact McNemar $p = 9.54\times10^{-7}$) and from 0 to 12 of 150 Qwen records (8.00\%, 4.64--13.46\%; $p = 4.88\times10^{-4}$), while fabrication stayed at 0.00\% on both backbones. All 33 normalized values are \Jsc{} sign corrections that the arm-blind consensus had already labeled correct repair, no normalized record remained hard-flagged, and the normalizer changed no record in either control suite. In practice B1 gives high recovery with a frontier model, whereas C preceded by the normalizer gives a deterministic guarantee that no ungrounded number enters the database, which matters most for smaller models and for reference datasets.

\subsection{Hard-Flag Filtering or Repair Does Not Change Downstream PCE Prediction}
\label{sec:res5}

\begin{figure}
\centering
\includegraphics[width=\linewidth]{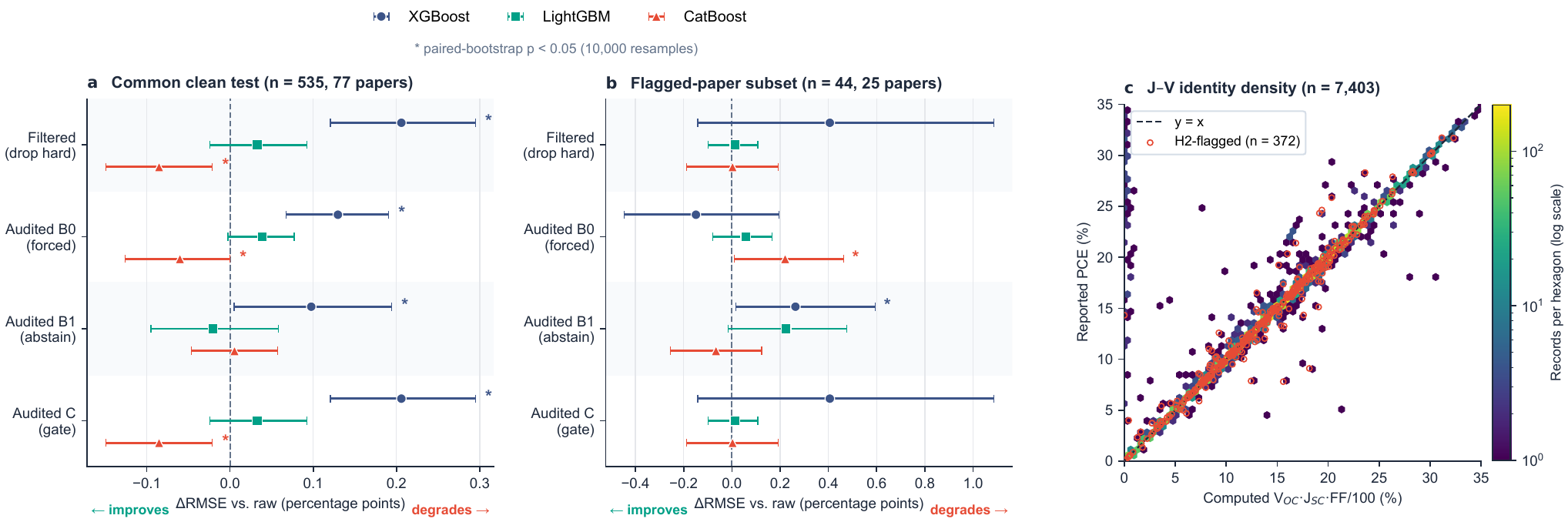}
\caption{Downstream PCE prediction and the empirical $J$--$V$ identity. (a,b) Paired-bootstrap change in test RMSE relative to training on raw records (10,000 resamples, 95\% intervals) for XGBoost, LightGBM and CatBoost on (a) the common clean test set (535 devices, 77 papers) and (b) the flagged-paper subset (44 devices, 25 papers). Shaded bands separate training variants; asterisks mark paired-bootstrap $p < 0.05$. The audited-C variant is identical to the filtered variant. (c) Log-density of reported PCE against $\Voc\cdot\Jsc\cdot\mathrm{FF}/100$ for the 7,403 Stage 1 records with all four metrics inside the display window ($0 <$ PCE and computed PCE $\leq 35\%$, \Voc{} $\leq 3$~V, \Jsc{} $\leq 60$~mA\,cm$^{-2}$, FF $\leq 100\%$); open circles mark 372 of the 375 H2-flagged records (three lie outside the window), and the dashed line is $y = x$.}
\label{fig:ml}
\end{figure}

None of the five training variants changed PCE prediction consistently across the three learners (Table~\ref{tab:ml} and Figure~\ref{fig:ml}a). On the common clean test set, filtering hard-flagged records worsened XGBoost by $+0.206$\pp{} RMSE, left LightGBM unchanged ($+0.033$\pp) and improved CatBoost by $-0.085$\pp. Arm~C produced exactly the filtered training set, because it accepted no edits on real records. Several of these paired-bootstrap differences are significant, but they point in opposite directions for different learners, and none is significant under the Nadeau--Bengio test except LightGBM after B1 repair ($p = 0.049$, an improvement of $-0.021$\pp{} whose bootstrap $p$ is 0.607), which would not survive correction for nine comparisons. On the flagged-paper subset (Figure~\ref{fig:ml}b), B0 repair worsened CatBoost ($+0.221$\pp, bootstrap $p = 0.038$), B1 repair worsened XGBoost ($+0.263$\pp, $p = 0.037$), and all Nadeau--Bengio $p$ values lay between 0.244 and 0.984.

\begin{table}
\caption{Downstream PCE Prediction under Five Training Variants}
\label{tab:ml}
\footnotesize
\begin{tabular}{@{}llrrrrlrr@{}}
\toprule
Variant & $n_\mathrm{train}$ & Model & RMSE & MAE & $R^2$ & \makecell{$\Delta$RMSE vs raw\\ \ci{95\% CI}} & Boot.\ $p$ & N--B $p$ \\
\midrule
\multicolumn{9}{@{}l}{\textbf{A. Common clean test set} (535 devices, 77 papers)} \\
raw & 10,306 & XGBoost & 5.967 & 4.700 & 0.203 & reference & & \\
 & & LightGBM & 5.899 & 4.676 & 0.221 & reference & & \\
 & & CatBoost & 6.093 & 4.830 & 0.169 & reference & & \\
filtered$^{a}$ & 10,008 & XGBoost & 6.173 & 4.833 & 0.147 & \makecell{$+$0.206\\ \ci{$+$0.120, $+$0.295}} & $<$0.001 & 0.217 \\
 & & LightGBM & 5.932 & 4.675 & 0.213 & \makecell{$+$0.033\\ \ci{$-$0.024, $+$0.092}} & 0.262 & 0.050 \\
 & & CatBoost & 6.008 & 4.758 & 0.192 & \makecell{$-$0.085\\ \ci{$-$0.149, $-$0.021}} & 0.010 & 0.623 \\
audited B0 & 10,291 & XGBoost & 6.097 & 4.799 & 0.168 & \makecell{$+$0.130\\ \ci{$+$0.068, $+$0.190}} & $<$0.001 & 0.693 \\
 & & LightGBM & 5.938 & 4.696 & 0.211 & \makecell{$+$0.039\\ \ci{$-$0.002, $+$0.077}} & 0.064 & 0.841 \\
 & & CatBoost & 6.033 & 4.741 & 0.186 & \makecell{$-$0.060\\ \ci{$-$0.126, $-$0.000}} & 0.049 & 0.569 \\
audited B1 & 10,010 & XGBoost & 6.065 & 4.763 & 0.177 & \makecell{$+$0.098\\ \ci{$+$0.005, $+$0.194}} & 0.040 & 0.328 \\
 & & LightGBM & 5.879 & 4.620 & 0.227 & \makecell{$-$0.021\\ \ci{$-$0.095, $+$0.058}} & 0.607 & 0.049 \\
 & & CatBoost & 6.098 & 4.804 & 0.168 & \makecell{$+$0.005\\ \ci{$-$0.046, $+$0.057}} & 0.837 & 0.879 \\
\midrule
\multicolumn{9}{@{}l}{\textbf{B. Flagged-paper subset} (44 devices, 25 papers)} \\
raw & 10,758 & XGBoost & 5.235 & 3.957 & 0.034 & reference & & \\
 & & LightGBM & 4.907 & 3.886 & 0.151 & reference & & \\
 & & CatBoost & 5.137 & 3.903 & 0.069 & reference & & \\
filtered$^{a}$ & 10,412 & XGBoost & 5.640 & 4.356 & $-$0.122 & \makecell{$+$0.406\\ \ci{$-$0.141, $+$1.086}} & 0.155 & 0.984 \\
 & & LightGBM & 4.920 & 3.841 & 0.147 & \makecell{$+$0.013\\ \ci{$-$0.099, $+$0.108}} & 0.814 & 0.764 \\
 & & CatBoost & 5.140 & 3.917 & 0.068 & \makecell{$+$0.003\\ \ci{$-$0.188, $+$0.192}} & 0.942 & 0.338 \\
audited B0 & 10,709 & XGBoost & 5.085 & 4.086 & 0.088 & \makecell{$-$0.149\\ \ci{$-$0.446, $+$0.194}} & 0.425 & 0.244 \\
 & & LightGBM & 4.964 & 3.942 & 0.131 & \makecell{$+$0.057\\ \ci{$-$0.078, $+$0.166}} & 0.359 & 0.953 \\
 & & CatBoost & 5.358 & 4.115 & $-$0.012 & \makecell{$+$0.221\\ \ci{$+$0.010, $+$0.463}} & 0.038 & 0.277 \\
audited B1 & 10,414 & XGBoost & 5.498 & 4.240 & $-$0.066 & \makecell{$+$0.263\\ \ci{$+$0.016, $+$0.594}} & 0.037 & 0.862 \\
 & & LightGBM & 5.132 & 3.966 & 0.072 & \makecell{$+$0.224\\ \ci{$-$0.016, $+$0.476}} & 0.080 & 0.727 \\
 & & CatBoost & 5.072 & 3.907 & 0.093 & \makecell{$-$0.066\\ \ci{$-$0.256, $+$0.123}} & 0.565 & 0.373 \\
\bottomrule
\end{tabular}

\smallskip
\parbox{\linewidth}{\footnotesize RMSE, MAE and $\Delta$RMSE in percentage points of PCE. Boot., paired test-set bootstrap (10,000 resamples); N--B, Nadeau--Bengio corrected $t$-test over five DOI-grouped folds. $^{a}$Arm~C accepted no edits on real records, so the audited-C training set equals the filtered set. Training pools exclude all test DOIs and device fingerprints of the respective test set, which is why $n_\mathrm{train}$ differs between panels.}
\end{table}

This null result follows from the error anatomy of Section~\ref{sec:res2} rather than from a lack of statistical power. First, the hard-flagged rows are few: removing them takes 298 rows out of 10,306 training records (2.9\%). Second, they are not very wrong. Most hard flags are faithful copies of small inconsistencies in the source, and the H2 records lie close to the identity line in Figure~\ref{fig:ml}c (median relative difference 1.17\%, which for a typical 15--20\% device is about 0.2 percentage points), an order of magnitude below the test RMSE of roughly 5--6 percentage points. Third, and most important, the errors that matter for training are invisible to the rules. The gold set estimates that 44.74\% of unflagged records are silent errors, 94.4\% of them extra devices or records from non-empirical papers; they carry plausible PCE values with descriptors that do not belong to a real target device, and filtering or repairing the 3.05\% of hard-flagged records leaves all of them in place. The benchmark is also limited by its features: eight descriptors explain only about a fifth of the variance ($R^2 \approx 0.2$), as expected for descriptors that omit the fabrication and processing parameters carrying much of the predictive signal for perovskite efficiency \cite{Lu2022Experimental,Li2024Process,Han2026Provenance}, so label noise of either kind has a ceiling on how much it can move RMSE. Improving ML-ready perovskite data therefore starts upstream, with paper-level screening for empirical device studies and device-level scope rules, before any physics-based post-processing. The same separation is standard elsewhere in materials informatics: computed and measured properties are distinct data sources \cite{Schleder2019Review,Choudhary2020JARVIS} whose systematic differences must be modelled explicitly when they are combined \cite{Jha2019Transfer}, and curated experimental databases verify each entry against its source \cite{Gibaldi2025MOSAEC}.

\begin{figure}
\centering
\includegraphics[width=0.6\linewidth]{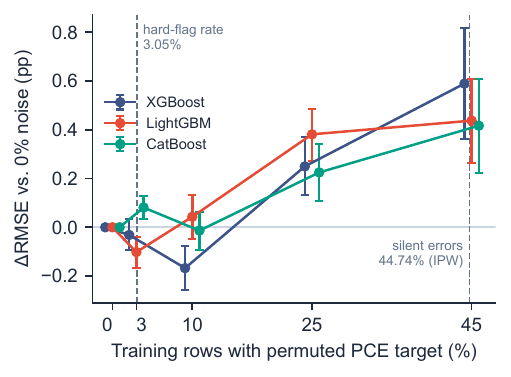}
\caption{Sensitivity of the PCE benchmark to training-label noise. Change in test RMSE on the common clean test set (535 devices) relative to the uncorrupted filtered training pool (10,008 records) when a nested fraction of training rows has its PCE targets permuted among themselves. Error bars are 95\% paired-bootstrap intervals (10,000 resamples); points are offset horizontally for legibility. Dashed lines mark the corpus hard-flag rate (3.05\%) and the IPW estimate of silent extraction errors (44.74\%).}
\label{fig:noise}
\end{figure}

The noise-injection experiment calibrates how large a training-label defect must be before this benchmark can detect it (Figure~\ref{fig:noise} and Table~\ref{tab:noise}). With 3\% or 10\% of training targets permuted, $\Delta$RMSE ranged from $-0.167$ to $+0.081$ percentage points, with signs that varied between learners and between levels. Some of these contrasts were significant by paired bootstrap in both directions, but none by the Nadeau--Bengio test. This band is the variance of the benchmark itself, and the contrasts from filtering or repairing hard-flagged records (at most 0.206 percentage points, also of inconsistent sign) are of the same size. Consistent degradation appeared only at 25\% noise, where RMSE rose by $+0.225$ to $+0.381$ percentage points for all three learners, and at 45\%, where it rose by $+0.417$ to $+0.589$ percentage points with Nadeau--Bengio $p \leq 0.0323$ for every learner. Random permutation breaks every link between descriptors and target, whereas real scope over-extraction attaches values from related devices or conditions that remain partly correlated with the descriptors. The curve is therefore an upper bound on the damage per corrupted row. It nonetheless indicates that a defect at the 3\% scale of the hard flags is undetectable here, whereas one at the 45\% scale of the silent errors could matter, which again points to scope control rather than physics-based repair as the lever for downstream accuracy.

\begin{table}
\caption{Change in Test RMSE under Injected Training-Label Noise}
\label{tab:noise}
\footnotesize
\begin{tabular}{@{}llll@{}}
\toprule
Noise & XGBoost & LightGBM & CatBoost \\
\midrule
3\% & \makecell{$-$0.032 \ci{$-$0.093, $+$0.032}\\ 0.323; 0.883} & \makecell{$-$0.102 \ci{$-$0.166, $-$0.039}\\ 0.001; 0.0914} & \makecell{$+$0.081 \ci{$+$0.034, $+$0.127}\\ 0.0004; 0.898} \\
10\% & \makecell{$-$0.167 \ci{$-$0.257, $-$0.075}\\ 0.0002; 0.0696} & \makecell{$+$0.043 \ci{$-$0.048, $+$0.131}\\ 0.345; 0.135} & \makecell{$-$0.014 \ci{$-$0.092, $+$0.063}\\ 0.736; 0.532} \\
25\% & \makecell{$+$0.250 \ci{$+$0.131, $+$0.369}\\ $<$0.0001; 0.0003} & \makecell{$+$0.381 \ci{$+$0.272, $+$0.486}\\ $<$0.0001; 0.0165} & \makecell{$+$0.225 \ci{$+$0.106, $+$0.342}\\ 0.0004; 0.0551} \\
45\% & \makecell{$+$0.589 \ci{$+$0.363, $+$0.817}\\ $<$0.0001; 0.0021} & \makecell{$+$0.437 \ci{$+$0.265, $+$0.607}\\ $<$0.0001; 0.0323} & \makecell{$+$0.417 \ci{$+$0.224, $+$0.610}\\ 0.0002; 0.0038} \\
\bottomrule
\end{tabular}

\smallskip
\parbox{\linewidth}{\footnotesize Each cell gives $\Delta$RMSE in percentage points relative to 0\% noise with its 95\% paired-bootstrap interval (10,000 resamples), followed by the paired-bootstrap $p$ and the Nadeau--Bengio $p$. RMSE at 0\% noise: XGBoost 6.173, LightGBM 5.932, CatBoost 6.008 (identical to the filtered variant in Table~\ref{tab:ml}). Fractions of targets actually changed: 3.00\%, 9.98\%, 24.97\% and 44.98\%.}
\end{table}

\section{Limitations and Implications for Scientific Data Mining}
\label{sec:limits}

Several limitations bound these conclusions. Restricting the corpus to CC-BY articles with JATS XML from Europe PMC was a deliberate reproducibility choice, because it allows every source context and table behind a record to be redistributed legally and read without optical recognition, although articles from subscription journals or available only as PDF may show different table conventions and error rates. The pruned context of at most 8,500 characters and eight paragraphs can omit secondary devices in long articles, and the three image-only tables could not be read; because the gate checks evidence against the same pruned context, a value that exists only outside it is treated as ungrounded. Extending provenance checks to image-only tables and figures would require grounding each value in a region of the image, an approach now being explored with expert-annotated visual reasoning chains in medical imaging \cite{LeDuc2025SChain}. The gold set covers 100 papers, so IPW intervals are wide (for example 56.31--85.46\% for the source-anomaly share), and the annotation team consisted of two annotators. Of the 492 adjudicated value changes, 369 were labeled by a single annotator; the 123-case overlap supports their reliability (95.93\% agreement) but cannot exclude systematic errors shared by both annotators. Stage~2 was evaluated with two backbones and one prompt per arm, and the abstention-only arm was run with one backbone; other models or prompts may fabricate at different rates, although the contrasts among B0, B1 and C pointed the same way on both backbones. The abstention-only arm isolates the abstention option, but the source-fidelity objective and the ban on back-calculation that close the remaining gap were not separated from each other. Its fabrication rate is known only within bounds because the 93 field edits it introduced after unblinding were deliberately left unlabeled to keep every label arm-blind, yet both of its comparisons remain decisive at the least favourable bound (Holm-adjusted $p \leq 1.78\times10^{-15}$). The gate trades recall for safety: it recovered 56\% of injected errors, against 100\% for unfiltered provenance-grounded repair, because evidence that does not name the device nearby is rejected. Finally, the ML benchmark uses tabular descriptors without processing information \cite{Su2025Descriptors}, and permuted targets only approximate real over-extraction, so the sensitivity of richer models to realistic label defects may differ. The benchmark's eight descriptors explain only about a fifth of the variance ($R^2 \approx 0.2$), but the noise-injection calibration shows that it registers target corruption consistently once 25\% or more of training targets are permuted, so the null effect at the 3\% scale of the hard flags reflects the small size of that defect rather than a benchmark blind to label noise. Upstream classification of paper and device scope, which targets the 44.74\% of unflagged records with silent errors, is explicitly left to follow-up work, together with a benchmark of its RMSE gain.

The implications reach beyond perovskites. Any pipeline that couples LLM extraction to a domain validator, whether charge balance for inorganic formulas, mass and energy balances in process data or thermodynamic consistency in catalysis, creates the same incentive that we observed: when a record fails, the easiest way to satisfy the validator is to change a number. Three practices follow from our data. Repair prompts should state source fidelity, not constraint satisfaction, as the objective, forbid back-calculation and include an explicit way to report that the source is inconsistent, in the spirit of evaluating document assistants on whether they attribute or abstain \cite{Buchmann2024Abstain} and of uncertainty-based abstention, which reduces hallucinated answers in question answering \cite{Tomani2024Abstention}. In our experiments the abstention option alone left between 17.11\% and 40.27\% of records fabricated, whereas the full change of objective removed nearly all fabrication. Any edit that enters a database should be checked deterministically against the source text, which costs no tokens and closed the remaining gap, and routine convention fixes such as sign normalization belong in a deterministic step before that check rather than in the model. Where a value must be derived from a governing relation, it should be stored as derived and tagged as such, as some extraction workflows already do \cite{Rameshbabu2026Tables}, rather than written over the reported value. And extraction benchmarks should score faithfulness to the source separately from physical consistency \cite{Wallat2025Faithfulness,Tan2026Limits}, since a record can be perfectly consistent and wrong, or inconsistent and faithful. Physics rules remain useful, but their output is best read as a provenance alarm that routes records to abstention and review.

The closest methodological parallel we know of comes from a different modality. BedBench, a controlled audit of 3D reasoning in vision-language models, argues that accuracy alone does not establish visual reasoning and evaluates models instead by exact correctness, consistent use of the properties they recover, and dependence on the image \cite{LeDuc2026BedBench}. Each criterion has a counterpart in our audit. For exact correctness, BedBench scores a per-color count as correct only when every color and its count are right together; humans reached 93.3\% on that task and the best model 7.2\%. We likewise judge a record by whether its values match the source for the right device and measurement condition, and physics rules say little about this: most hard flags mark inconsistencies printed in the article (71.56\%, IPW), while scope over-extraction affects an estimated 44.74\% of records that pass every rule. For consistent use, BedBench found that a fine-tuned model named the most common colors correctly in only 35.0\% of cases from images, against 74.2\% when given its own per-color counts as text, and a probe recovered exact counts from the visual features at the language model's input on 65.0\% of objects against 3.0\% for the model's own answers; information available at the input was not used. Forced repair shows the same gap in extraction: the model can satisfy the $J$--$V$ identity without using the values printed in the article, by back-calculating PCE or copying a number from a neighbouring row. For evidence dependence, BedBench's image-removal controls showed that some scores survive without the image, through constant answers or, in one fixed-layout multiple-choice task, by always choosing the same option. Our provenance gate applies the same test to every edit, accepting a value only if it can be located in the context the model was given, and it brought fabrication to 0.00\% on both backbones. The two settings differ in one respect that matters for design. BedBench generates its objects procedurally and filters ambiguous samples, so every question has an exact answer. Published articles offer no such guarantee: for the many records whose source is itself inconsistent, the faithful output is a source-inconsistent verdict or abstention rather than any number, so an audit of extraction must count abstention as a correct outcome. Taken together, the two studies suggest that audits of model outputs in scientific settings should report exact correctness, consistency and dependence on evidence as separate quantities rather than as a single accuracy.

\section{Conclusions}

We audited 15,139 LLM-extracted device records from 1,785 open-access perovskite solar cell articles against a blind, stratified human gold standard. Deterministic physics rules mostly expose inconsistencies that already exist in the published tables (71.56\% of hard flags, IPW) and miss the dominant error class, scope over-extraction, which affects an estimated 44.74\% of unflagged records. Asking a model to repair flagged records without an abstention option produced constraint-satisfying fabrication in 91.28\% (GPT) and 85.33\% (Qwen) of cases, including 99.31\% and 98.55\% of records whose efficiency mismatch was within ordinary rounding. An abstention option alone left 17.11--40.27\% fabrication. A provenance-grounded repair objective that also forbids back-calculation reduced fabrication to 0.00\% and 0.67\%, a zero-token provenance gate brought both backbones to 0.00\%, and a deterministic sign normalizer before the gate restored 7.05\% and 8.00\% correct repairs without fabrication. Neither filtering nor repair changed downstream PCE prediction consistently, which is what the error anatomy predicts: the benchmark registered label noise consistently only once at least 25\% of training targets were corrupted. For literature-mined materials data, faithfulness to the source should be enforced by abstention and provenance checks, while accuracy gains must come from better control of which papers and devices are extracted in the first place.

\begin{suppinfo}
The Supporting Information is available free of charge. It contains the full screening flow; the extraction and repair prompts with their SHA-256 hashes, including the line-by-line difference between the forced-repair and abstention-only prompts; the annotation guideline; the H2 tolerance sensitivity table; all McNemar tests, including the diagnostic and cross-backbone comparisons; the five adjudicated disagreements of the 123-case subset with the XML evidence used to resolve them; and per-field agreement statistics for the 30-paper gold overlap.
\end{suppinfo}

\section*{Data and Software Availability}
All data used in this study are derived from CC-BY articles. The frozen article manifest with its SHA-256 digest, the extraction and repair outputs, the consensus annotation sets for the gold set and the 492 Stage~2 cases, and the analysis outputs underlying every table and figure will be deposited in a public archive with a persistent identifier before publication. The source code for parsing, extraction, physics verification, provenance gating, statistical analysis and figure generation will be released under an open-source license in the same deposit. The models gpt-6-sol and claude-sonnet-5-5 were accessed through an OpenAI-compatible chat-completions interface and qwen-3.8-27b through the Cerebras OpenAI-compatible chat-completions interface, in December 2026, under the model identifiers given in Section~\ref{sec:stage1methods}; the saved Stage~2, rerun and triangulation outputs carry a timestamp for every call.

\bibliography{references}

\end{document}